\documentclass[10pt,twocolumn,letterpaper]{article}

\usepackage[pagenumbers]{wacv}   

\usepackage{times}
\usepackage{epsfig}
\usepackage{graphicx}
\usepackage{amsmath}
\usepackage{amssymb}
\usepackage{amsthm}
\newtheorem{proposition}{Proposition}
\usepackage{booktabs}
\usepackage{multirow}
\usepackage{array}
\usepackage[table]{xcolor}
\usepackage[pagebackref,breaklinks,colorlinks]{hyperref}
\usepackage[capitalize]{cleveref}   

\usepackage{xspace}
\providecommand{\etal}{et al.\@\xspace}

\def\wacvPaperID{****} 
\def\confName{WACV}
\def\confYear{2027}

\begin{document}

\title{Forgetting-Resistant Few-Shot Adaptation in Medical Imaging via Localized Plasticity in Kolmogorov--Arnold Networks}

\author{
Shivam Zample\\
Indian Institute of Technology Ropar
\and
Abhishek Singh Sambyal\\
University of Oulu
\and
Deepti R. Bathula\\
Indian Institute of Technology Ropar
}

\maketitle

\begin{abstract}

   Few-shot learning is attractive for medical image classification, where annotations for rare conditions are scarce. Clinical deployment, however, demands stability as well as plasticity: adapting to a new diagnostic task must not silently degrade performance on already-validated ones. We argue that a major source of catastrophic forgetting in gradient-based meta-learning is structural—the globally coupled weights of MLP adaptation layers cause every task update to perturb the entire parameter space. We propose the Kolmogorov–Arnold Meta Learner (KAML), which replaces the linear transformations in the metric learner and task-specific classifier with KAN layers. Because KANs parameterize each connection as locally supported B-splines, coefficient updates have functionally localized influence, giving an architectural bias toward interference-resistant adaptation. On MedMNIST and Messidor-2, KAML improves few-shot accuracy over its MLP counterpart at moderate overhead ($5–12$\% memory, $22–40$\% adaptation time), and under sequential adaptation it reduces—sometimes reverses—source-task forgetting across narrow-to-moderate domain shifts. It remains competitive with elastic weight consolidation (EWC), which explicitly penalizes changes to parameters deemed important for previous tasks, while incurring lower end-to-end cost. Update heatmaps and spline visualizations on these benchmarks show that KAN coefficient updates are sparse and localized when the required adaptation is small. Under extreme cross-modality shift (fundus→OCT), however, this locality no longer holds: adapting to the target demands large coefficient movements, and KAML forgets the source more than the baselines.

\end{abstract}

\section{Introduction}
\label{sec:intro}

Medical image analysis systems frequently encounter rare pathologies for which annotated data are scarce. Few-shot learning (FSL) has therefore emerged as a promising paradigm, enabling rapid adaptation to novel diagnostic categories from minimal supervision~\cite{finn2017maml,snell2017protonet}. Clinical deployment, however, requires more than fast adaptation: models must incorporate new diagnostic knowledge without degrading previously validated competencies. This exposes a stability--plasticity tradeoff—models must be plastic enough to learn new tasks, yet stable enough to preserve prior ones. In safety-critical domains, silent degradation of an already-validated capability is arguably a worse failure mode than slow adaptation, yet the forgetting behavior of few-shot learners has received far less attention than their adaptation speed.

In gradient-based meta-learning, this tradeoff is largely governed by the structure of the task-specific adaptation layers. Most contemporary approaches rely on Multi-Layer Perceptron (MLP) transformations within metric heads or task-adaptation modules. Their globally coupled linear weights propagate gradient updates across the entire parameter space, which is expressive but induces cross-task interference: adapting to a new task can perturb decision boundaries from previously learned ones, causing functional drift and catastrophic forgetting~\cite{kirkpatrick2017ewc,serra2018hat}.

We posit that this limitation is structural rather than purely optimization-driven, and investigate localized functional parameterization as a remedy. We replace MLP layers with Kolmogorov--Arnold Networks (KANs), which parameterize connections through learnable univariate functions built from locally supported B-spline bases~\cite{liu2024kan}, so that coefficient updates are confined to restricted regions of the input domain. This yields the Kolmogorov--Arnold Meta Learner (KAML), a three-stage framework combining shared convolutional feature extraction, channel-wise modulation, and KAN-based metric and task learners.

\vspace{2pt}\noindent\textbf{Novelty \& relation to prior KAN work}

The Kolmogorov--Arnold layer itself is not our contribution: it was introduced by Liu \etal~\cite{liu2024kan}, and Lee \etal~\cite{lee2025kanforget} already observed that KANs forget \emph{differently} from MLPs in standard continual-learning settings. Our contribution is neither the layer nor the bare observation that KAN dynamics differ, but a mechanism-level account tying the compact support of B-spline coefficient updates to cross-task interference during few-shot sequential adaptation (\cref{prop:locality}), together with the resulting \emph{failure boundary}: the locality benefit holds only while the required adaptation stays spatially local, so we predict---and empirically confirm---that it reverses under an extreme modality shift where the active-support union expands across the input domain. To our knowledge this is the first study to characterize \emph{when} and \emph{why} localized parameterization helps or hurts source-task retention in meta-learned medical image classifiers, rather than reporting a single benchmark win.

We evaluate KAML on three MedMNIST benchmarks~\cite{yang2021medmnist,yang2023medmnistv2}, two larger histopathology and dermoscopy transfers, and a cross-modality task from EyePACS fundus images~\cite{eyepacs2015} to retinal OCT~\cite{oct2021}. Across narrow-to-moderate domain shifts, KAML preserves---and in several settings improves---source-task performance where the MLP counterpart degrades by up to $-2.46\%$, remaining competitive with an EWC-regularized MLP without its Fisher-matrix overhead or penalty-strength search. The advantage is bounded: under the extreme EyePACS$\rightarrow$OCT shift, where fitting the target demands large, wide-support coefficient updates, KAML forgets the source more than either baseline even as it attains the highest novel-domain accuracy.

Our contribution is to investigate whether the localized parameterization of KANs reduces adaptation-induced interference under sequential tasks, and to delineate where this bias helps and where it does not. Specifically:
\begin{itemize}
\item We propose KAML, a KAN-based meta-learning framework for few-shot medical image classification, and show it improves accuracy over its MLP counterpart---particularly in low-shot regimes---under identical Conv4 and ResNet-25 backbones at modest computational overhead.
\item We characterize the localized functional influence of B-spline coefficient updates mathematically (\cref{prop:locality}), contrasting it with the global influence of MLP weight updates, and support it with parameter update heatmaps, spline visualizations, and latent geometry.
\item We show this locality reduces source-task degradation during sequential few-shot adaptation across MedMNIST shifts in both directions, two larger histopathology/dermoscopy benchmarks, and different encoders, and we identify a failure mode under extreme cross-modality shift that the locality account predicts.
\end{itemize}

\section{Methodology}
\label{sec:method}

\subsection{Preliminaries}

Meta-learning trains models over a distribution of tasks $\mathcal{T} \sim p(\mathcal{T})$, where each task $\mathcal{T}_i$ is an episode comprising a support set $\mathcal{S}_i$ and a query set $\mathcal{Q}_i$, typically formulated as an $N$-way $K$-shot classification problem. The model adapts to each episode using $\mathcal{S}_i$ and is evaluated on $\mathcal{Q}_i$, so that the meta-parameters $\theta$ learn an initialization that is inherently adaptable:
\begin{equation}
  \min_{\theta} \; \mathbb{E}_{\mathcal{T}_i \sim p(\mathcal{T})} \Big[ \mathcal{L}_{\mathcal{Q}_i}\big(\theta - \alpha \nabla_{\theta} \mathcal{L}_{\mathcal{S}_i}(\theta)\big) \Big],
  \label{eq:meta}
\end{equation}
where $\alpha$ is the inner-loop learning rate and the outer update uses a meta learning rate $\beta$. During meta-testing the same adapt-then-evaluate procedure is applied to episodes drawn from novel, disjoint classes.

\subsection{Kolmogorov--Arnold Meta Learner (KAML)}

To ensure a controlled and fair comparison between globally coupled and localized functional parameterizations, we adopt the meta-learning framework of Jiang \etal~\cite{jiang2022mlml} and replicate its architecture and training protocol, replacing \emph{only} the MLP-based metric and task adaptation modules with KAN layers. This isolates the effect of parameterization---global linear transformations versus localized spline-based functions---so that performance and stability differences can be attributed directly to the adaptation layers rather than to backbone, optimization, or training changes.

\begin{figure*}[t]
  \centering
  \includegraphics[width=0.80\linewidth]{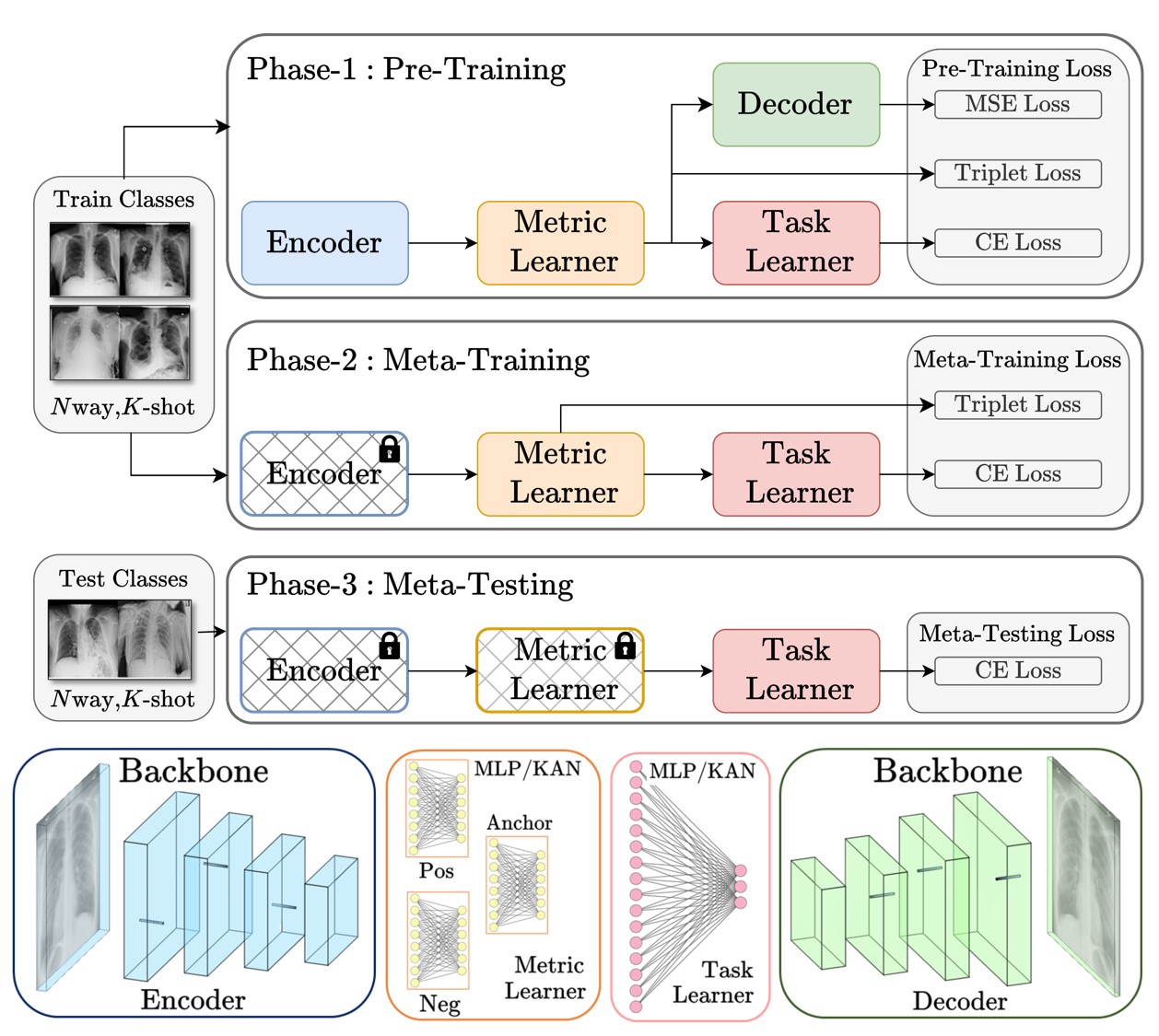}
  \caption{Kolmogorov--Arnold Meta Learner (KAML) framework illustrating the three-stage training pipeline: (1) representation learning via multi-task transfer learning, (2) episodic meta-training, and (3) meta-testing with few-shot adaptation.}
  \label{fig:framework}
\end{figure*}

The framework consists of three components: an auto-encoder ($F_{AE}$), a metric-learner ($F_{ML}$), and a task-learner ($F_{TL}$). $F_{AE}$ and $F_{ML}$ learn transferable latent representations; their parameters from the initial phase are retained and reused during meta-learning to facilitate rapid and stable task adaptation, while $F_{TL}$ is task-dependent.

\vspace{2pt}\noindent\textbf{Autoencoder --}
$F_{AE}$ is a self-supervised convolutional encoder--decoder trained with a mean-squared reconstruction loss $\mathcal{L}_{AE}$ between the input image and its reconstruction. Minimizing $\mathcal{L}_{AE}$ yields semantically consistent, information-preserving latent representations that provide robust features for subsequent metric learning and task adaptation.

\vspace{2pt}\noindent\textbf{Metric Learner --}
$F_{ML}$ imposes discriminative structure on the latent embeddings through triplet supervision (anchor, positive, negative), minimizing a standard margin-based triplet loss $\mathcal{L}_{ML}$ that enforces intra-class compactness and inter-class separability. In the original framework the metric module used two shared MLP layers across the triplet branches; we replace it with a single KAN layer while retaining parameter sharing, preserving the architectural symmetry of the triplet design while shifting from globally coupled linear transformations to localized spline-based mappings.

\vspace{2pt}\noindent\textbf{Task Learner --}
$F_{TL}$ is a task-specific classifier trained from scratch for each episode with the cross-entropy loss $\mathcal{L}_{CE}$ over the classes present in the current task. The original single fully connected MLP layer is replaced with a single KAN layer, keeping the overall training protocol unchanged so that observed differences arise from the functional parameterization rather than from optimization or task design.

\vspace{2pt}\noindent\textbf{Scaling--Shifting Feature Modulation --}
To adapt convolutional representations without destabilizing pretrained filters, the baseline applies channel-wise Scaling--Shifting (SS) modulation, $\tilde{F} = \gamma \odot F + \beta$ with learnable $\gamma, \beta \in \mathbb{R}^{C}$: one parameter set after the frozen $F_{AE}$ for lightweight feature fine-tuning during meta-learning, and one after the frozen $F_{ML}$ for task-level adjustment of the metric embeddings during meta-testing.

\vspace{2pt}\noindent\textbf{Localized Functional Parameterization with KAN --}
Conventional linear transformations $y = \sigma(Wx + b)$ induce strong parameter coupling, which may lead to interference during adaptation. We therefore replace them in both $F_{ML}$ and $F_{TL}$ with a KAN parameterization, in which each scalar weight is substituted by a learnable univariate function $\phi_{i,j}(\cdot)$ built from B-spline basis functions:
\begin{equation}
  y_j = \sum_{i=1}^{d} \phi_{i,j}(x_i), \quad \phi_{i,j}(x) = \sum_{k=1}^{K} c_{i,j,k} B_k(x),
  \label{eq:univariate_function}
\end{equation}
where $d$ is the number of input features, $K$ the number of basis functions, $B_k(x)$ locally supported basis functions, and $c_{i,j,k}$ learnable coefficients. The structural property we exploit is that this parameterization confines the functional influence of each parameter.

\begin{proposition}[Localized functional influence of KAN coefficients]
\label{prop:locality}
Consider a KAN edge $\phi(x)=\sum_{r=1}^{M} c_r B_r(x)$, where $B_r$ are order-$k$ B-spline basis functions with compact support $S_r = \operatorname{supp}(B_r) = [\xi_r, \xi_{r+k}]$. Let $c'_r = c_r + \Delta c_r$ denote arbitrary coefficient updates. Then $\Delta\phi(x) = \phi'(x) - \phi(x) = \sum_{r=1}^{M} \Delta c_r B_r(x)$, and
\begin{equation}
  \Delta\phi(x) = 0 \qquad \forall\, x \notin \Omega_{\mathcal{U}} := \bigcup_{r:\, \Delta c_r \neq 0} S_r.
  \label{eq:locality}
\end{equation}
\end{proposition}

\noindent\emph{Proof.} Immediate from the compact-support property $B_r(x) = 0$ for $x \notin S_r$. \hfill$\square$

Thus, irrespective of which coefficients are optimized or how, each coefficient's functional influence is confined to an interval of width $|S_r| \approx kh$ for grid spacing $h$, and the total perturbation is supported on the union of active basis supports. Under gradient descent this also holds in the update direction, since $\partial\phi/\partial c_r = B_r(x)$: coefficients whose supports do not contain the observed inputs receive zero gradient. By contrast, an MLP edge $\psi(x) = wx$ perturbed by $\Delta w$ changes by $\Delta\psi(x) = \Delta w\, x$, nonzero over essentially the entire input domain---a single weight update has global functional influence. Note what \cref{prop:locality} does and does not claim. Since all coefficients are trainable, KAN adaptation need not be globally sparse; the perturbation is structurally confined rather than intrinsically global. Crucially, the size of the protected region depends on the data: if adaptation drives many coefficients whose supports span a broad, previously inactive region of the input domain, the active-support union $\Omega_{\mathcal{U}}$ can grow to cover source-relevant intervals, and confinement no longer implies non-interference. Whether this locality translates into reduced cross-task interference during sequential adaptation---and where it stops doing so---is the empirical hypothesis this paper tests (\cref{sec:results_stability,sec:results_eyepacs,sec:results_mech}).

\subsection{Multi-Stage Training Strategy}

\noindent\textbf{Stage 1: Multi-Task Transfer Learning --}
The encoder, decoder, KAN-based metric learner, and a base task-learner are jointly optimized on base classes. Learnable uncertainty weights $w_1$ and $w_2$ balance the objectives:
\begin{equation}
  \mathcal{L}_{S1} = 0.05\,\mathcal{L}_{AE} + \frac{1}{2e^{w_1}}\mathcal{L}_{ML} + \frac{1}{2e^{w_2}}\mathcal{L}_{CE} + (w_1 + w_2),
\end{equation}
encouraging a representation space shaped by both generative and discriminative objectives.

\vspace{2pt}\noindent\textbf{Stage 2: Episodic Meta-Training --}
The convolutional backbone is frozen; optimization is restricted to the SS parameters and the KAN metric-learner coefficients. In each episode a temporary task-specific classifier is optimized on the support set through an inner-loop update, followed by a meta-update minimizing the query-set loss.

\vspace{2pt}\noindent\textbf{Stage 3: Few-Shot Adaptation (Meta-Test) --}
For each novel-class episode, a fresh metric learner and classifier instance is adapted with 10 gradient steps on the support set, allowing the localized B-spline functions to adjust decision boundaries for the novel classes while the frozen backbone preserves general feature representations.

\section{Experimental Setup}
\label{sec:setup}

\noindent\textbf{Datasets.}
Experiments use three MedMNIST benchmarks~\cite{yang2021medmnist,yang2023medmnistv2}: \textbf{BloodMNIST} (blood-cell microscopy, eight classes), \textbf{PathMNIST} (colorectal histopathology, nine tissue classes), and \textbf{ChestMNIST} (chest X-rays, fourteen thoracic categories). Each uses a disjoint base/novel class split---e.g., BloodMNIST assigns labels 
$\{1,2,3,6,7\}$ as base and $\{0,4,5\}$ as novel---with lower-frequency classes held out as novel to simulate realistic few-shot scenarios. To test whether the observed stability carries over to full-resolution data, we add two narrow-gap transfers: \textbf{NCT-CRC-HE-100K}~\cite{kather2019} colorectal histology with evaluation on the held-out \textbf{CRC-VAL-HE-7K} set (target ``CRCH'', $128\times128$), and \textbf{HAM10000}~\cite{ham10000} $\rightarrow$
 \textbf{BCN20000}~\cite{bcn20000} dermoscopy. As the sharpest test, we adapt sequentially from the large-scale \textbf{EyePACS} fundus dataset~\cite{eyepacs2015} to the \textbf{Retinal OCT} dataset~\cite{oct2021}, a substantial cross-modality shift. Finally, \textbf{Messidor-2}~\cite{messidor2014}---1{,}748 fundus images graded for diabetic-retinopathy severity across five levels---serves in the identical-backbone controlled study.


\vspace{2pt}\noindent\textbf{Implementation Details.}
Two backbones are used---Conv4, a lightweight four-block convolutional network, and the deeper ResNet-25---with KAML and the MLP baseline always compared under \emph{identical} backbones (\cref{sec:results_fsl,sec:results_backbone}). Experiments use 3-way $K$-shot settings, $K \in \{1, 5, 10\}$; the ResNet-25 study in \cref{sec:results_backbone} uses $K \in \{1, 3, 5\}$, 3-way on BloodMNIST and 2-way on Messidor-2. The framework is implemented in PyTorch. Stage 1 pre-trains for 5 epochs with Adam (lr $10^{-3}$, reconstruction weight 0.05, uncertainty weights learned). Stage 2 meta-trains with Adam (lr $10^{-4}$), adapting the task-specific classifier with 5 SGD steps (lr $10^{-2}$) per episode; Stage 3 meta-test adaptation uses 10 steps at the same rate. We report mean accuracy with 95\% confidence intervals over 6000 evaluation episodes. The baseline Metric Learner uses two shared MLP layers and a single fully connected classifier; KAML replaces these with single KAN layers (grid size 5, cubic B-spline bases), leaving parameter sharing and the training protocol unchanged. The sequential-adaptation study adds an EWC-regularized MLP baseline~\cite{kirkpatrick2017ewc}, with penalty strength $\lambda$ selected per target over $\{1,10,100,1000\}$. Computational cost---peak GPU memory, per-episode adaptation time, inference latency, end-to-end wall-clock---is measured on identical hardware.

\section{Results and Discussion}
\label{sec:results}

\subsection{Benchmarking against State-of-the-Art}
\label{sec:results_fsl}

\begin{table}[t]
\centering
\caption{3-way classification accuracy (\%). \textbf{Bold} and \underline{underlined} mark best and second-best per dataset. Mean $\pm$ 95\% CI over 6000 episodes.}
\label{tab:fsl}
\resizebox{\linewidth}{!}{%
\begin{tabular}{llcccc}
\toprule
 & Method & Backbone & 1-shot & 5-shot & 10-shot \\
\midrule
\multirow{9}{*}{\rotatebox[origin=c]{90}{BloodMNIST}}
 & MAML~\cite{finn2017maml}        & ResNet25 & 54.37 $\pm$ 0.89 & 56.54 $\pm$ 0.75 & 57.69 $\pm$ 0.66 \\
 & ProtoNet~\cite{snell2017protonet} & ResNet25 & 57.40 $\pm$ 1.16 & 71.62 $\pm$ 0.95 & 73.23 $\pm$ 0.55 \\
 & RelationNet~\cite{sung2018relation} & ResNet25 & 56.62 $\pm$ 0.99 & 61.14 $\pm$ 0.48 & 66.79 $\pm$ 0.66 \\
 & Versa~\cite{gordon2018versa}    & ResNet25 & 59.63 $\pm$ 0.79 & 62.79 $\pm$ 0.53 & 64.63 $\pm$ 0.49 \\
 & R2D2~\cite{bertinetto2018r2d2}  & ResNet25 & 55.93 $\pm$ 0.79 & 68.06 $\pm$ 0.60 & \textbf{82.66 $\pm$ 0.47} \\
 & ANIL~\cite{raghu2019anil}       & ResNet25 & 61.28 $\pm$ 0.81 & \underline{72.62 $\pm$ 0.61} & 74.36 $\pm$ 0.64 \\
 & MLML~\cite{jiang2022mlml}       & ResNet25 & \textbf{63.47 $\pm$ 0.94} & 71.97 $\pm$ 0.66 & \underline{76.21 $\pm$ 0.50} \\
 \rowcolor{lightgray}
 & MLML~\cite{jiang2022mlml}       & Conv4    & 53.41 $\pm$ 0.97 & 62.39 $\pm$ 0.59 & 63.81 $\pm$ 0.54 \\
 \rowcolor{lightgray}
 & KAML (ours)                     & Conv4    & \underline{61.89 $\pm$ 0.31} & \textbf{72.78 $\pm$ 0.20} & 74.69 $\pm$ 0.17 \\
\midrule
\multirow{9}{*}{\rotatebox[origin=c]{90}{PathMNIST}}
 & MAML~\cite{finn2017maml}        & ResNet25 & 56.45 $\pm$ 0.84 & 74.16 $\pm$ 0.62 & 75.71 $\pm$ 0.58 \\
 & ProtoNet~\cite{snell2017protonet} & ResNet25 & 60.03 $\pm$ 1.00 & 74.06 $\pm$ 0.57 & \underline{79.30 $\pm$ 0.48} \\
 & RelationNet~\cite{sung2018relation} & ResNet25 & \underline{63.70 $\pm$ 0.35} & 69.96 $\pm$ 0.57 & 70.65 $\pm$ 0.55 \\
 & Versa~\cite{gordon2018versa}    & ResNet25 & 63.04 $\pm$ 0.61 & \underline{74.98 $\pm$ 0.66} & 75.55 $\pm$ 0.55 \\
 & R2D2~\cite{bertinetto2018r2d2}  & ResNet25 & 61.71 $\pm$ 0.67 & 71.44 $\pm$ 0.54 & 74.35 $\pm$ 0.54 \\
 & ANIL~\cite{raghu2019anil}       & ResNet25 & 48.24 $\pm$ 0.87 & 64.29 $\pm$ 0.70 & 68.15 $\pm$ 0.74 \\
 & MLML~\cite{jiang2022mlml}       & ResNet25 & \textbf{66.59 $\pm$ 0.99} & \textbf{75.03 $\pm$ 0.53} & 76.16 $\pm$ 0.49 \\
  \rowcolor{lightgray}
 & MLML~\cite{jiang2022mlml}       & Conv4    & 44.04 $\pm$ 0.78 & 49.74 $\pm$ 0.80 & 51.63 $\pm$ 0.74 \\
  \rowcolor{lightgray}
 & KAML (ours)                     & Conv4    & 54.82 $\pm$ 0.31 & 70.48 $\pm$ 0.20 & \textbf{80.02 $\pm$ 0.17} \\
\midrule
\multirow{9}{*}{\rotatebox[origin=c]{90}{ChestMNIST}}
 & MAML~\cite{finn2017maml}        & ResNet25 & 39.96 $\pm$ 0.72 & 46.83 $\pm$ 0.78 & 48.69 $\pm$ 0.73 \\
 & ProtoNet~\cite{snell2017protonet} & ResNet25 & 38.42 $\pm$ 0.99 & 46.43 $\pm$ 1.05 & 49.37 $\pm$ 0.72 \\
 & RelationNet~\cite{sung2018relation} & ResNet25 & 40.23 $\pm$ 0.76 & 42.80 $\pm$ 0.71 & 43.11 $\pm$ 0.60 \\
 & Versa~\cite{gordon2018versa}    & ResNet25 & 37.94 $\pm$ 0.81 & 45.81 $\pm$ 0.63 & 47.13 $\pm$ 0.58 \\
 & R2D2~\cite{bertinetto2018r2d2}  & ResNet25 & 41.46 $\pm$ 0.76 & 46.11 $\pm$ 0.73 & \underline{51.23 $\pm$ 0.76} \\
 & ANIL~\cite{raghu2019anil}       & ResNet25 & 33.43 $\pm$ 0.56 & 35.89 $\pm$ 0.77 & 38.58 $\pm$ 0.69 \\
 & MLML~\cite{jiang2022mlml}       & ResNet25 & \underline{43.37 $\pm$ 0.90} & \underline{47.95 $\pm$ 0.76} & 50.58 $\pm$ 0.73 \\
 \rowcolor{lightgray} 
 & MLML~\cite{jiang2022mlml}       & Conv4    & 38.80 $\pm$ 0.83 & 45.54 $\pm$ 0.76 & 47.81 $\pm$ 0.76 \\
 \rowcolor{lightgray} 
 & KAML (ours)                     & Conv4    & \textbf{45.94 $\pm$ 0.27} & \textbf{48.78 $\pm$ 0.23} & \textbf{51.49 $\pm$ 0.22} \\
\bottomrule
\end{tabular}}
\end{table}

\cref{tab:fsl} summarizes 3-way few-shot accuracy across the three MedMNIST datasets. Under identical Conv4 backbones, KAML consistently improves over the MLML baseline, with the largest gains in the low-data regime: 1-shot accuracy rises from 53.41\% to 61.89\% on BloodMNIST and from 44.04\% to 54.82\% on PathMNIST. Performance continues to improve with support size without early saturation, reaching the best 10-shot accuracy on PathMNIST (80.02\%). On the more challenging ChestMNIST, which exhibits higher intra-class variability, KAML attains the highest accuracy across all shot settings, improving 1-shot accuracy by over 7\% compared to MLML.

\subsection{Backbone-Controlled Comparison \& Cost}
\label{sec:results_backbone}

\begin{table}[t]
\centering
\caption{Backbone-controlled study: KAML \&  MLML retrained from scratch with ResNet-25 backbone on BloodMNIST (3-way) \& Messidor-2 (2-way); cost measured on identical hardware.}
\label{tab:resnet}
\resizebox{\linewidth}{!}{%
\begin{tabular}{lllcccc}
\toprule
& Method & Setting & Acc.(\%) & Mem.(MB) & ms/ep \\
\midrule
\multirow{6}{*}{\rotatebox[origin=c]{90}{BloodMNIST}}
 & MLML & 3-way 1-shot & 41.54 $\pm$ 0.23 & 195.2 & 122.7 \\
 \rowcolor{lightgray} & KAML & 3-way 1-shot & \textbf{42.82 $\pm$ 0.20} & 216.4 & 155.4 \\
 & MLML & 3-way 3-shot & 48.71 $\pm$ 0.21 & 209.1 & 127.0 \\
 \rowcolor{lightgray} & KAML & 3-way 3-shot & \textbf{54.84 $\pm$ 0.20} & 234.8 & 155.6 \\
 & MLML & 3-way 5-shot & 50.31 $\pm$ 0.20 & 249.8 & 133.4 \\
 \rowcolor{lightgray} & KAML & 3-way 5-shot & \textbf{56.17 $\pm$ 0.18} & 275.3 & 162.9 \\
\midrule
\multirow{6}{*}{\rotatebox[origin=c]{90}{Messidor-2}}
 & MLML & 2-way 1-shot & 49.02 $\pm$ 0.16 & 212.9 & 104.0 \\
 \rowcolor{lightgray} & KAML & 2-way 1-shot & \textbf{50.30 $\pm $0.21} & 230.5 & 146.0 \\
 & MLML & 2-way 3-shot & 48.68 $\pm$ 0.15 & 221.2 & 104.4 \\
 \rowcolor{lightgray} & KAML & 2-way 3-shot & \textbf{50.18 $\pm$ 0.13} & 231.4 & 146.4 \\
 & MLML & 2-way 5-shot & 48.36 $\pm$ 0.15 & 221.7 & 112.4 \\
 \rowcolor{lightgray} & KAML & 2-way 5-shot & \textbf{50.39 $\pm$ 0.14} & 240.2 & 152.8 \\
\bottomrule
\end{tabular}}
\end{table}

A natural concern is whether the gains in \cref{tab:fsl} are an artifact of the lightweight Conv4 backbone. To rule this out, we retrained both KAML and MLML from scratch with an identical ResNet-25 backbone under a common controlled protocol on BloodMNIST (3-way, 1/3/5-shot) and on the real-world Messidor-2 fundus benchmark (2-way, 1/3/5-shot); see \cref{tab:resnet}. Absolute accuracies under this protocol are not directly comparable to \cref{tab:fsl}, and the relevant quantity is the paired difference. On BloodMNIST, KAML improves over MLML by $+1.28\%$ (1-shot), $+6.13\%$ (3-shot), and $+5.86\%$ (5-shot); on Messidor-2, by $+1.28\%$, $+1.50\%$, and $+2.03\%$, mirroring the Conv4 pattern and indicating that the benefit of localized parameterization is not tied to a particular feature extractor. We report the Messidor-2 numbers with a caveat: both models sit close to the 2-way chance level of 50\%, reflecting how difficult five-grade severity discrimination is from one to five support images per class in this transfer setting. KAML remains consistently and statistically above chance across all shot settings (lower confidence bounds of 50.09--50.25\%) while MLML falls below it, but we view these results as evidence of a consistent relative advantage rather than of clinically useful absolute performance. \cref{tab:resnet} also reports computational cost: KAML incurs roughly 5--12\% additional GPU memory and 22--40\% additional per-episode adaptation time (22--27\% on BloodMNIST, 36--40\% on Messidor-2)---a moderate cost given the accuracy and stability gains, though reducing the expense of spline evaluation remains future work.

\subsection{Stability \& Resilience to Forgetting}
\label{sec:results_stability}

\begin{table}[t]
\centering
\caption{Stability under sequential domain adaptation.
(a) A PathMNIST-trained model is sequentially adapted to BloodMNIST (narrow gap) and ChestMNIST (wide gap).
(b) A BloodMNIST-trained model is sequentially adapted to PathMNIST (narrow gap) and ChestMNIST (wide gap).
$\Delta = \mathrm{Acc}_{post} - \mathrm{Acc}_{pre}$ is the change in source-task accuracy after adaptation.
MLP is the unregularized baseline ($\lambda=0$); MLP+EWC uses $\lambda$ selected over $\{1,10,100,1000\}$.
Bold marks the best $\Delta$ per cell.}
\label{tab:stability_combined}

\resizebox{\linewidth}{!}{%
\begin{tabular}{clccccc}
\toprule
\multicolumn{7}{c}{\textbf{(a) PathMNIST $\rightarrow$ Target}} \\
\midrule
Target & Shot & Model & Acc$_{pre}$$\uparrow$ & Acc$_{novel}$$\uparrow$
& Acc$_{post}$$\uparrow$ & $\Delta$$\uparrow$ \\
\midrule

\multirow{9}{*}{\rotatebox[origin=c]{90}{\shortstack{BloodMNIST\\(Narrow Gap)}}}
& \multirow{3}{*}{1}  & MLP
& 76.26 & 57.21 & 77.75 & $\mathbf{+1.49}$ \\
& & MLP+EWC
& 75.15 & 69.43 & 75.74 & $+0.60$ \\
& & KAN (Ours)
& 82.29 & 60.87 & 81.03 & $-1.26$ \\

& \multirow{3}{*}{5} & MLP
& 78.57 & 76.62 & 77.31 & $-1.26$ \\
& & MLP+EWC
& 75.89 & 81.42 & 76.26 & $+0.37$ \\
& & KAN (Ours)
& 83.11 & 76.94 & 83.77 & $\mathbf{+0.66}$ \\

& \multirow{3}{*}{10} & MLP
& 77.75 & 82.99 & 75.45 & $-2.31$ \\
& & MLP+EWC
& 76.19 & 85.12 & 75.74 & $-0.45$ \\
& & KAN (Ours)
& 84.08 & 81.34 & 84.23 & $\mathbf{+0.15}$ \\

\midrule

\multirow{9}{*}{\rotatebox[origin=c]{90}{\shortstack{ChestMNIST\\(Wide Gap)}}}
& \multirow{3}{*}{1}  & MLP
& 68.30 & 34.06 & 68.60 & $+0.30$ \\
& & MLP+EWC
& 79.76 & 35.60 & 80.95 & $\mathbf{+1.19}$ \\
& & KAN (Ours)
& 69.05 & 37.24 & 69.20 & $+0.15$ \\

& \multirow{3}{*}{5} & MLP
& 73.74 & 38.31 & 73.66 & $\mathbf{-0.07}$ \\
& & MLP+EWC
& 80.58 & 36.78 & 80.36 & $-0.22$ \\
& & KAN (Ours)
& 74.03 & 39.21 & 73.74 & $-0.30$ \\

& \multirow{3}{*}{10} & MLP
& 75.82 & 39.98 & 74.85 & $-0.97$ \\
& & MLP+EWC
& 80.73 & 38.46 & 80.58 & $\mathbf{-0.15}$ \\
& & KAN (Ours)
& 77.01 & 41.21 & 75.82 & $-1.19$ \\

\bottomrule
\end{tabular}
}

\vspace{2mm}

\resizebox{\linewidth}{!}{%
\begin{tabular}{clccccc}
\toprule
\multicolumn{7}{c}{\textbf{(b) BloodMNIST $\rightarrow$ Target}} \\
\midrule
Target & Shot & Model & Acc$_{pre}$$\uparrow$ & Acc$_{novel}$$\uparrow$
& Acc$_{post}$$\uparrow$ & $\Delta$$\uparrow$ \\
\midrule

\multirow{9}{*}{\rotatebox[origin=c]{90}{\shortstack{PathMNIST\\(Narrow Gap)}}}
& \multirow{3}{*}{1} & MLP
& 92.26 & 59.52 & 91.22 & $-1.04$ \\
& & MLP+EWC
& 91.82 & 64.07 & 91.44 & $-0.37$ \\
& & KAN (Ours)
& 89.14 & 59.71 & 89.06 & $\mathbf{-0.07}$ \\

& \multirow{3}{*}{5} & MLP
& 91.67 & 74.22 & 89.21 & $-2.46$ \\
& & MLP+EWC
& 91.07 & 76.93 & 91.15 & $+0.07$ \\
& & KAN (Ours)
& 90.62 & 75.54 & 90.89 & $\mathbf{+0.27}$ \\

& \multirow{3}{*}{10} & MLP
& 90.85 & 79.67 & 88.62 & $-2.23$ \\
& & MLP+EWC
& 90.85 & 81.16 & 91.07 & $+0.22$ \\
& & KAN (Ours)
& 91.44 & 78.21 & 91.87 & $\mathbf{+0.43}$ \\

\midrule

\multirow{9}{*}{\rotatebox[origin=c]{90}{\shortstack{ChestMNIST\\(Wide Gap)}}}
& \multirow{3}{*}{1} & MLP
& 93.45 & 35.53 & 91.37 & $-2.08$ \\
& & MLP+EWC
& 89.36 & 34.83 & 89.73 & $\mathbf{+0.37}$ \\
& & KAN (Ours)
& 90.62 & 36.31 & 88.02 & $-2.60$ \\

& \multirow{3}{*}{5} & MLP
& 92.11 & 37.29 & 91.37 & $-0.74$ \\
& & MLP+EWC
& 90.62 & 38.54 & 90.33 & $-0.30$ \\
& & KAN (Ours)
& 90.18 & 38.02 & 90.10 & $\mathbf{-0.07}$ \\

& \multirow{3}{*}{10} & MLP
& 91.44 & 39.73 & 91.07 & $-0.37$ \\
& & MLP+EWC
& 90.77 & 38.40 & 91.29 & $\mathbf{+0.52}$ \\
& & KAN (Ours)
& 90.77 & 38.90 & 91.15 & $+0.37$ \\

\bottomrule
\end{tabular}
}

\end{table}

\begin{table}[t]
\centering
\caption{Additional narrow-gap sequential adaptation on larger benchmarks:
NCT-CRC-HE-100K$\rightarrow$CRCH ($128\times128$ histopathology, evaluated on held-out CRC-VAL-HE-7K)
and HAM10000$\rightarrow$BCN20000 (dermoscopy), using a Conv4 backbone.
$\Delta = \mathrm{Acc}_{post} - \mathrm{Acc}_{pre}$ is the change in source-task accuracy after adaptation.
MLP+EWC uses $\lambda=100$ (selected over $\{1,10,100,1000\}$).
Bold marks the best $\Delta$ per cell.}
\label{tab:stability_extra}

\resizebox{\linewidth}{!}{%
\begin{tabular}{clccccc}
\toprule
Target & Shot & Model & Acc$_{pre}$$\uparrow$ & Acc$_{novel}$$\uparrow$
& Acc$_{post}$$\uparrow$ & $\Delta$$\uparrow$ \\
\midrule

\multirow{9}{*}{\rotatebox[origin=c]{90}{\shortstack{CRCH\\(Narrow Gap)}}}
& \multirow{3}{*}{1}  & MLP
& 54.79 & 79.91 & 54.09 & $-0.70$ \\
& & MLP+EWC
& 55.86 & 82.68 & 55.44 & $-0.41$ \\
& & KAN (Ours)
& 64.10 & 77.07 & 64.68 & $\mathbf{+0.58}$ \\

& \multirow{3}{*}{5} & MLP
& 57.30 & 91.14 & 56.33 & $-0.97$ \\
& & MLP+EWC
& 54.48 & 91.36 & 54.03 & $-0.44$ \\
& & KAN (Ours)
& 65.08 & 89.19 & 64.80 & $\mathbf{-0.28}$ \\

& \multirow{3}{*}{10} & MLP
& 57.96 & 91.94 & 57.33 & $-0.63$ \\
& & MLP+EWC
& 54.41 & 93.43 & 53.85 & $\mathbf{-0.55}$ \\
& & KAN (Ours)
& 64.27 & 92.03 & 62.87 & $-1.41$ \\

\midrule

\multirow{9}{*}{\rotatebox[origin=c]{90}{\shortstack{BCN20000\\(Narrow Gap)}}}
& \multirow{3}{*}{1}  & MLP
& 73.96 & 37.11 & 72.69 & $-1.26$ \\
& & MLP+EWC
& 70.31 & 38.52 & 70.68 & $+0.37$ \\
& & KAN (Ours)
& 70.98 & 37.82 & 71.88 & $\mathbf{+0.89}$ \\

& \multirow{3}{*}{5} & MLP
& 73.21 & 43.00 & 71.13 & $-2.08$ \\
& & MLP+EWC
& 69.79 & 42.74 & 69.94 & $\mathbf{+0.15}$ \\
& & KAN (Ours)
& 72.25 & 42.60 & 71.88 & $-0.37$ \\

& \multirow{3}{*}{10} & MLP
& 71.06 & 45.81 & 69.72 & $-1.34$ \\
& & MLP+EWC
& 70.09 & 44.97 & 69.79 & $-0.30$ \\
& & KAN (Ours)
& 70.61 & 43.87 & 70.98 & $\mathbf{+0.37}$ \\

\bottomrule
\end{tabular}}
\end{table}

\noindent\textbf{Sequential adaptation protocol.}
(1) The model is trained on the source dataset; source performance is reported as $\mathrm{Acc}_{pre}$. (2) The trained model is sequentially adapted on multiple target-domain episodes \emph{the encoder is kept frozen, while the metric learner is adapted sequentially without resetting its parameters}; only the task-specific classifier is reinitialized per episode. Target performance is $\mathrm{Acc}_{novel}$. (3) The updated model is re-evaluated on the source domain as $\mathrm{Acc}_{post}$. Adaptation-induced forgetting is measured as $\Delta = \mathrm{Acc}_{post} - \mathrm{Acc}_{pre}$: $\Delta < 0$ indicates source-task forgetting, $\Delta \approx 0$ indicates retention, and $\Delta > 0$ indicates positive backward transfer.

\noindent\textbf{PathMNIST as source.}
For the narrow PathMNIST$\rightarrow$BloodMNIST shift (\cref{tab:stability_combined}), KAN gives the best retention once more than one shot is available ($\Delta=+0.66\%$ at 5-shot, $+0.15\%$ at 10-shot), where the plain MLP degrades by up to $-2.31\%$; the EWC baseline is stable but never the best in this block. For the wider PathMNIST$\rightarrow$ChestMNIST shift, all methods lose accuracy under the histopathology-to-X-ray modality gap and the ordering tightens: KAN is essentially tied with the MLP at 5-shot, while EWC's explicit anchoring gives it the edge at 1- and 10-shot. The contrast is the crux of the mechanism: in the narrow-gap regime the required adaptation is spatially confined, so the active-support union $\Omega_{\mathcal{U}}$ stays small and KAN's localized updates retain the source better than even EWC; as the gap widens this confinement is progressively lost and the ordering flips toward the explicit regularizer---a preview of the EyePACS$\rightarrow$OCT result below.

\noindent\textbf{BloodMNIST as source.}
\cref{tab:stability_combined} repeats the experiment in the reverse direction. On the narrow Blood$\rightarrow$Path shift the pattern is clean: as adaptation signal accumulates (5- and 10-shot) the plain MLP loses $-2.46\%$ and $-2.23\%$ on the source, whereas KAN turns these into small positive backward transfer ($+0.27\%$, $+0.43\%$), edging out even the EWC-regularized MLP ($+0.07\%$, $+0.22\%$). On the wider Blood$\rightarrow$Chest shift KAN is best at 5-shot ($-0.07\%$) but forgets more than both baselines at 1-shot ($-2.60\%$), and EWC is strongest at the extremes. We report the exceptions honestly: in the 1-shot Path$\rightarrow$Blood and 1-shot Blood$\rightarrow$Chest settings KAN forgets more than the MLP. With a single support example per class neither model moves far from its initialization, so the locality of KAN updates has little to act on. The stability advantage emerges precisely where forgetting is actually a risk---when repeated, informative updates accumulate over sequential tasks---which is the regime that matters for continual clinical deployment; where the domain gap is wide, explicit regularization (EWC) and localized plasticity (KAN) become complementary rather than strictly ordered.

\noindent\textbf{Larger narrow-gap benchmarks.}
To check that these patterns are not specific to MedMNIST's small images, we repeat the protocol on two larger benchmarks (\cref{tab:stability_extra}): NCT-CRC-HE-100K$\rightarrow$CRCH ($128\times128$ histopathology, evaluated on held-out CRC-VAL-HE-7K) and HAM10000$\rightarrow$BCN20000 (dermoscopy). The narrow-gap picture holds: KAN gives the best retention in four of six cells and is the only method with positive backward transfer at 1-shot on both benchmarks ($+0.58\%$ CRCH, $+0.89\%$ BCN20000), while the plain MLP forgets by up to $-2.08\%$. As on MedMNIST, the EWC baseline is competitive but requires a per-target penalty-strength search; KAN reaches comparable stability from architecture alone.

\subsection{Cross-Modality Adaptation: EyePACS $\rightarrow$ OCT}
\label{sec:results_eyepacs}

\begin{table}[t]
\centering
\caption{Stability under an \emph{extreme} cross-modality sequential shift on real-world clinical data: EyePACS~\cite{eyepacs2015} (source) $\rightarrow$ Retinal OCT-C8~\cite{oct2021} (target), Conv4 backbone; protocol of \cref{sec:results_stability}. MLP+EWC uses $\lambda=1000$. $\Delta = \mathrm{Acc}^{Source}_{post} - \mathrm{Acc}^{Source}_{pre}$; higher is better. Bold marks the best $\Delta$ per cell. Here the KAN locality benefit reverses: KAN adapts most strongly to the target but forgets the source severely.}
\label{tab:eyepacs}
\resizebox{\linewidth}{!}{%
\begin{tabular}{clccc}
\toprule
Shot & Model & Acc$^{Source}_{pre}$ & Acc$^{Target}_{novel}$ / Acc$^{Source}_{post}$ & $\Delta$ \\
\midrule
\multirow{3}{*}{1}  & MLP        & 74.26 & 46.89 / 75.30 & $\mathbf{+1.04}$ \\
                    & MLP+EWC    & 74.26 & 47.77 / 74.93 & $+0.67$ \\
                    & KAN (Ours) & 74.55 & 44.24 / 67.11 & $-7.44$ \\
\midrule
\multirow{3}{*}{5}  & MLP        & 73.81 & 47.07 / 72.62 & $-1.19$ \\
                    & MLP+EWC    & 73.81 & 47.34 / 73.88 & $\mathbf{+0.07}$ \\
                    & KAN (Ours) & 74.93 & 55.23 / 56.99 & $-17.93$ \\
\midrule
\multirow{3}{*}{10} & MLP        & 72.40 & 47.31 / 73.66 & $\mathbf{+1.26}$ \\
                    & MLP+EWC    & 72.40 & 46.74 / 73.29 & $+0.89$ \\
                    & KAN (Ours) & 72.02 & 63.32 / 53.57 & $-18.45$ \\
\bottomrule
\end{tabular}}
\end{table}

MedMNIST images are heavily downsampled, and the shifts considered so far are within-modality or moderate. A sharper test is an extreme cross-modality shift on full-resolution clinical data. \cref{tab:eyepacs} evaluates sequential adaptation from EyePACS fundus photographs to retinal OCT scans (Conv4 backbone), and here the locality advantage does not merely shrink---it reverses. KAN adapts aggressively to the OCT target, reaching the highest novel-domain accuracy at every shot count (up to 63.32\% vs.\ 47.31\% for the MLP at 10-shot), but it does so by moving its spline coefficients far enough to overwrite source-relevant structure, forgetting the fundus task by $-7.44\%$ to $-18.45\%$. The MLP moves less into the target and loses little on the source ($-1.19\%$ to $+1.26\%$), and the EWC-regularized MLP, which explicitly anchors source-important weights, is the most stable, retaining the source to within $\pm 1\%$ at every shot while sacrificing some novel-domain accuracy.

Two observations make this failure interpretable rather than anomalous. First, KAN's novel-domain accuracy grows monotonically with shots ($44.24\rightarrow55.23\rightarrow63.32\%$) while its forgetting deepens in lockstep ($-7.44\rightarrow-17.93\rightarrow-18.45\%$): the more the model is pushed to fit OCT, the more of its spline domain it must move, and the more of the source it erases. Second, this is exactly the regime \cref{prop:locality} does not protect against---when the target inputs populate a broad, previously inactive region of the input domain, the active-support union $\Omega_{\mathcal{U}}$ expands to cover source-relevant intervals, so structural confinement no longer implies non-interference. Locality is thus an inductive bias that suppresses forgetting only while the adaptation it must accommodate stays spatially local; a fundus$\rightarrow$OCT jump violates that premise. This delimits, rather than contradicts, the earlier results: KAN helps across the narrow-to-moderate shifts that dominate incremental clinical deployment, but for abrupt modality changes an explicit anchoring mechanism such as EWC---or a hybrid of the two---is preferable.

\subsection{Mechanistic Investigation: Localized Plasticity}
\label{sec:results_mech}

\begin{figure}[t]
\centering
\begin{minipage}{0.49\linewidth}
\centering
\includegraphics[width=\linewidth]{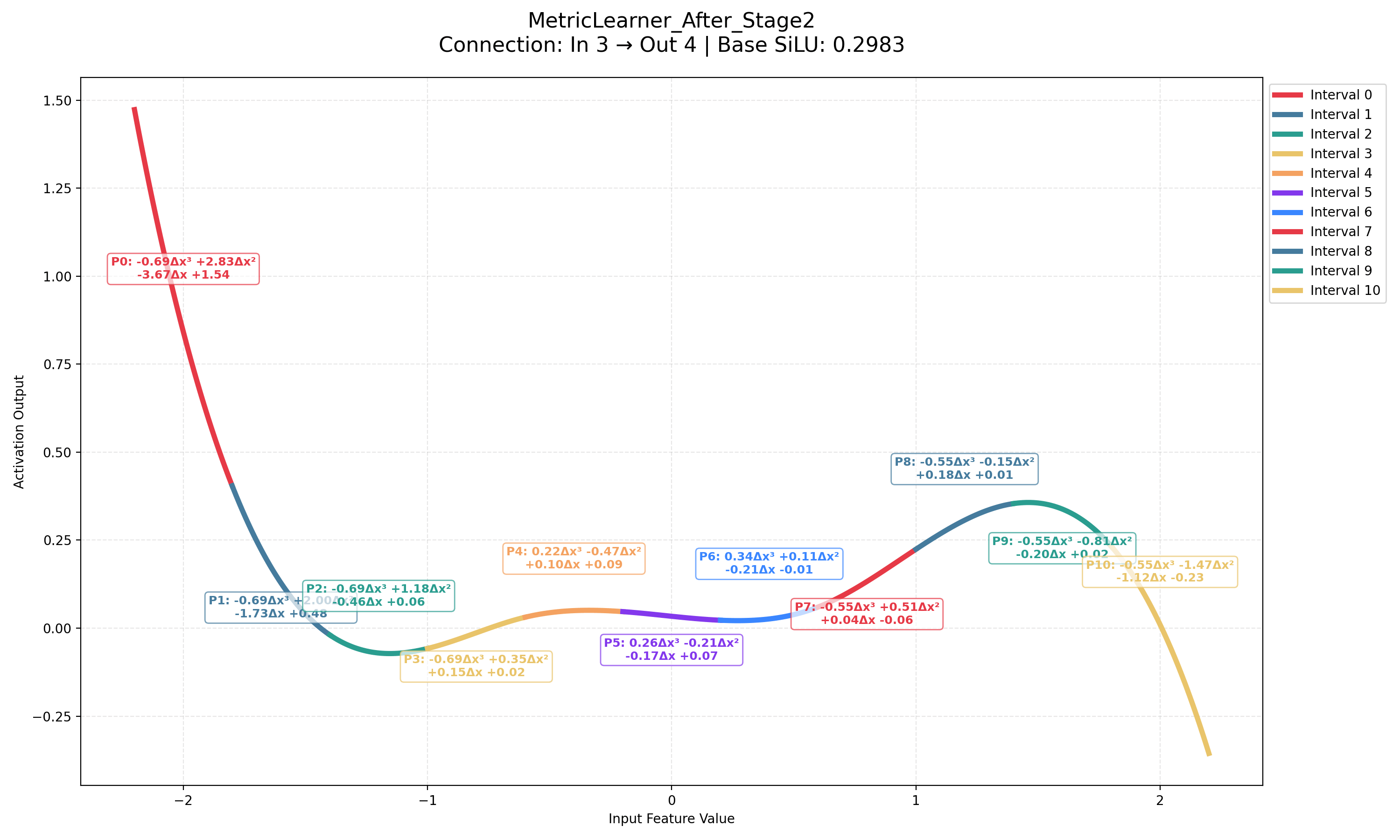}
\small (a) Meta-training state
\end{minipage}\hfill
\begin{minipage}{0.49\linewidth}
\centering
\includegraphics[width=\linewidth]{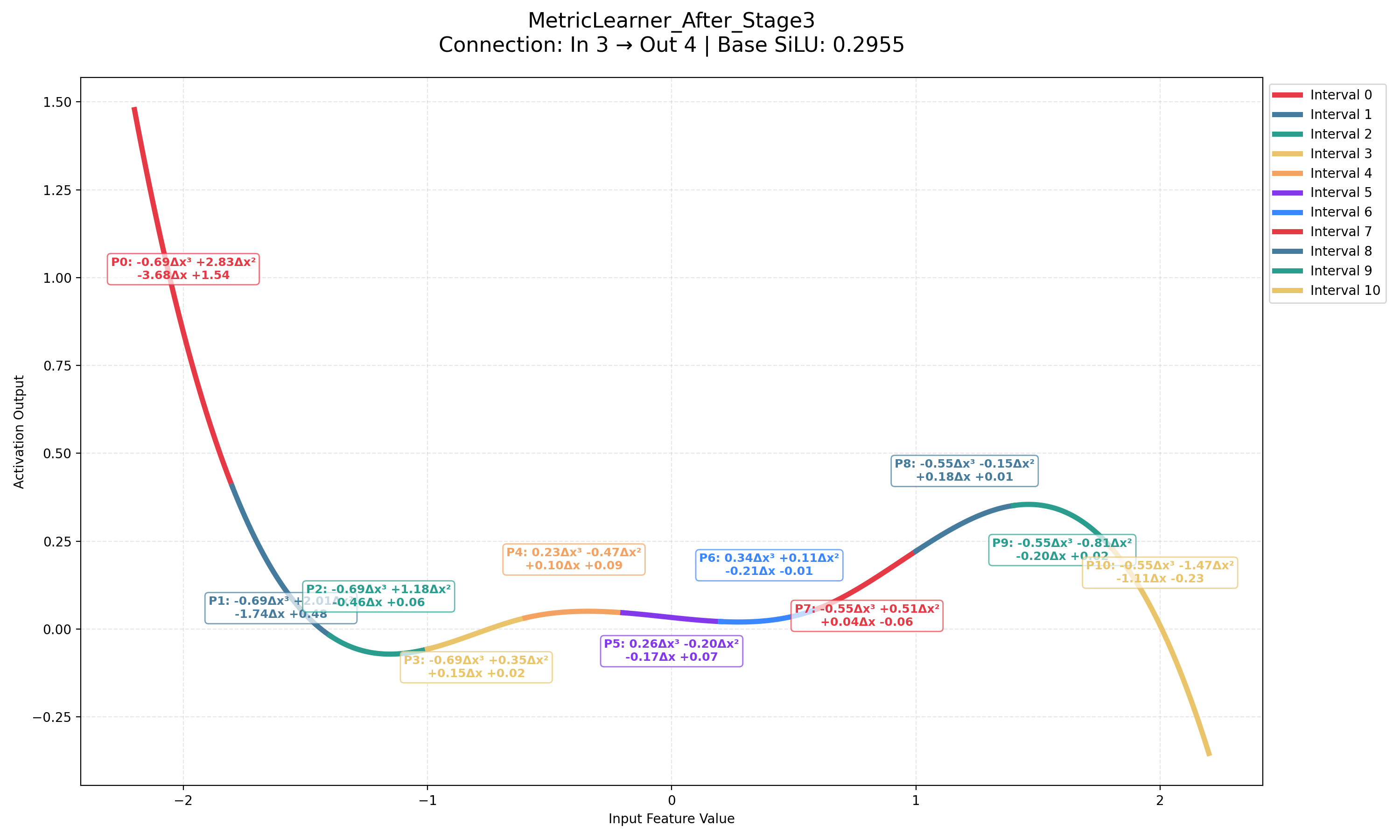}
\small (b) Post-adaptation state
\end{minipage}
\caption{Univariate spline function $\phi_{i,j}$ connecting input neuron $i=3$ to output neuron $j=4$ in the Metric Learner (PathMNIST, Conv4). (a) After base-task meta-training. (b) After sequential adaptation to 20 novel tasks. Only small changes occur in a few spline intervals ($P_0 \ldots P_{10}$), while the overall curve remains unchanged.}
\label{fig:spline}
\end{figure}

\begin{figure}[t]
\centering
\begin{minipage}{0.49\linewidth}
\centering
\includegraphics[width=\linewidth]{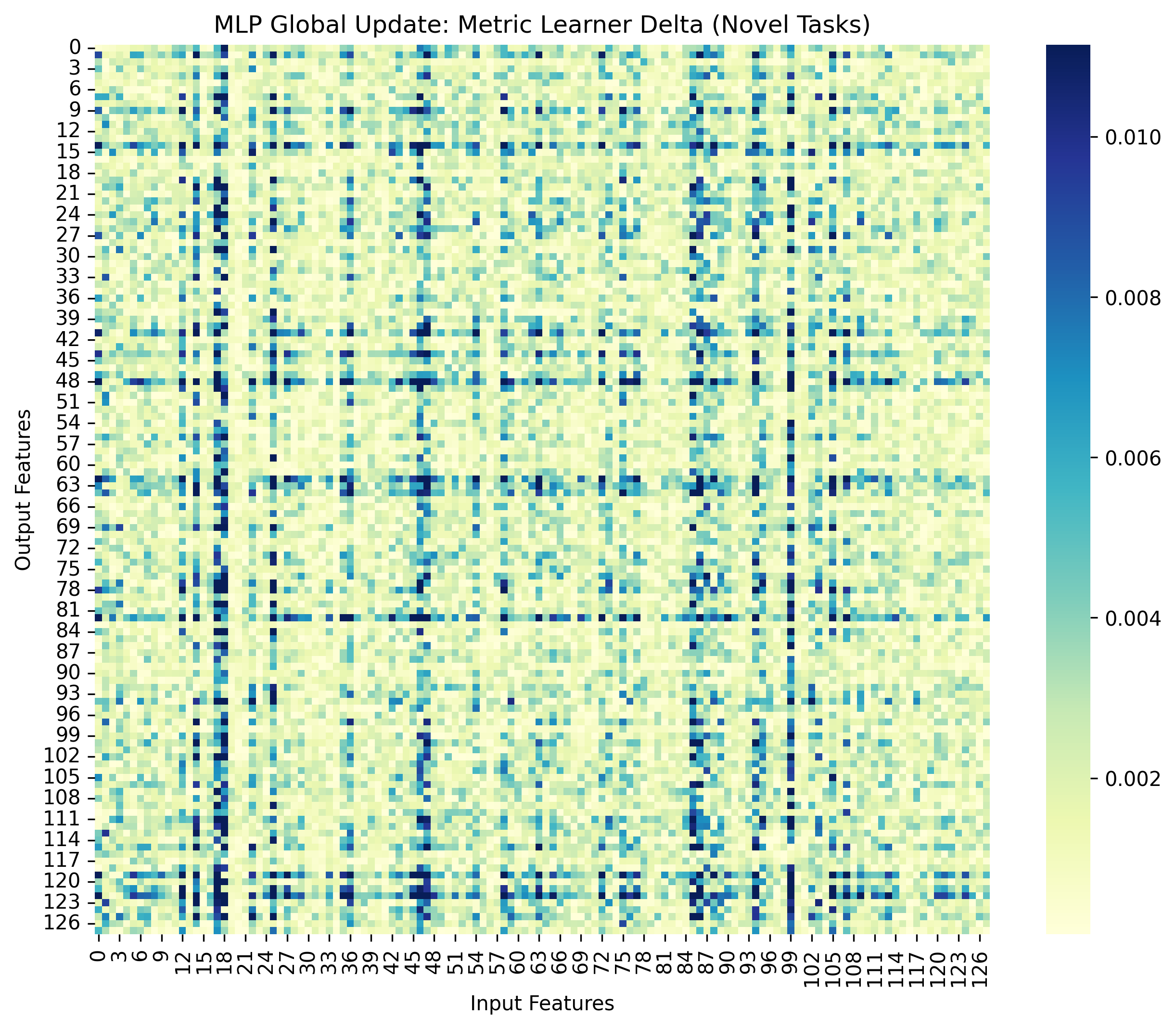}
\small (a) MLP, $|\Delta W| \approx 10^{-2}$
\end{minipage}\hfill
\begin{minipage}{0.49\linewidth}
\centering
\includegraphics[width=\linewidth]{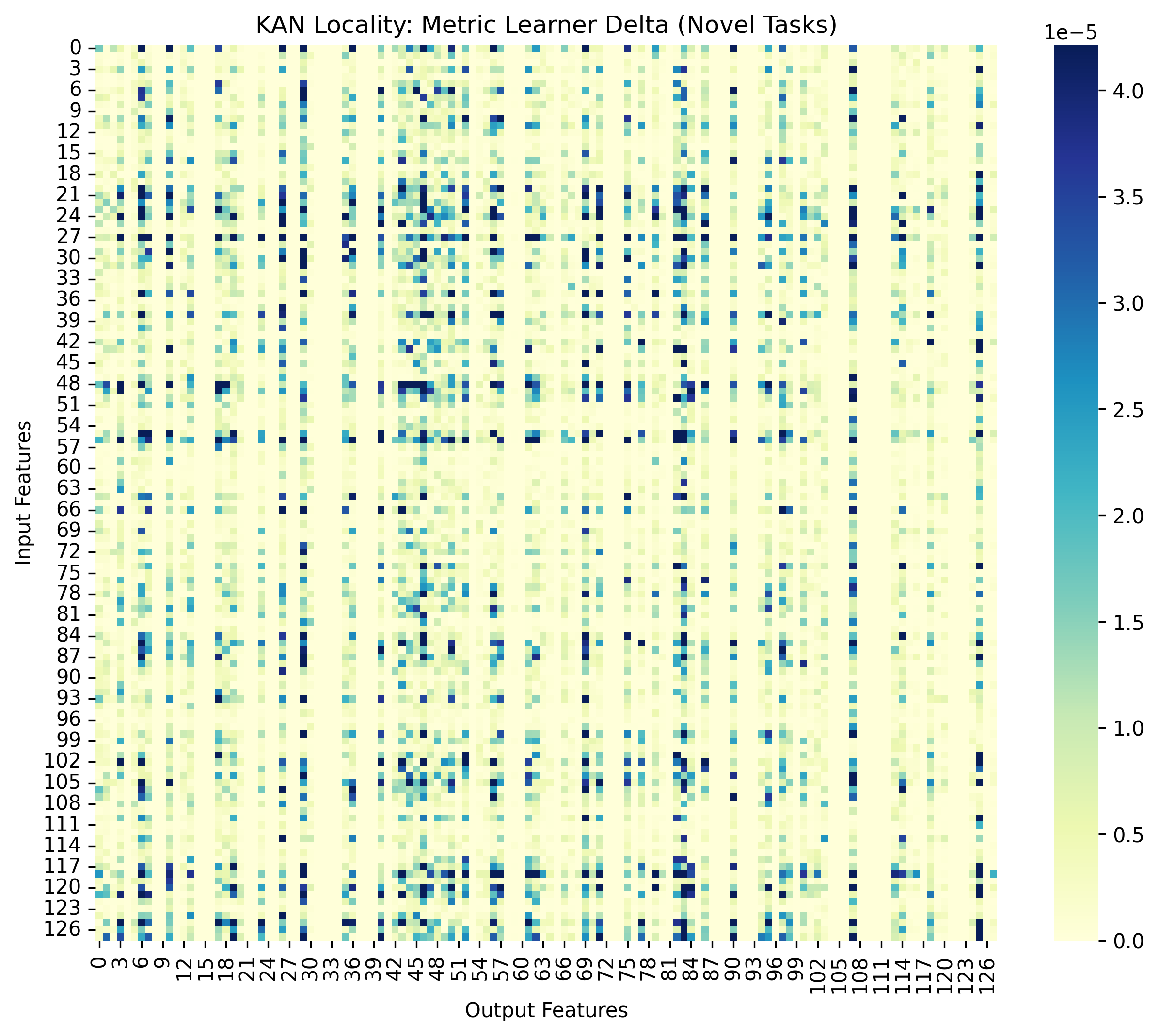}
\small (b) KAN, $|\Delta W| \approx 10^{-5}$
\end{minipage}
\caption{Heatmaps of absolute parameter updates ($|\Delta W|$) in the Metric Learner during \emph{narrow-gap} task adaptation (PathMNIST, Conv4). MLP changes are dense and global; KAN updates are sparse and localized.}
\label{fig:heatmap}
\end{figure}

To trace the source of the stability observed above---and of its breakdown---we analyze how representations evolve during meta-test adaptation. \cref{fig:spline} visualizes the change in input--output mappings under a narrow-gap shift: MLP layers exhibit broad functional displacement across the entire input domain, whereas KAN modifications remain confined to the spline regions associated with the novel-class features, leaving unrelated regions largely unchanged---the behavior predicted by \cref{prop:locality}, with the empirically active support union $\Omega_{\mathcal{U}}$ covering only a few spline intervals. \cref{fig:heatmap} quantifies this at the parameter level: the MLP shows dense weight changes on the order of $|\Delta W| \approx 10^{-2}$ distributed across the matrix, while KAN updates are sparse and roughly three orders of magnitude smaller ($|\Delta W| \approx 10^{-5}$). 
\emph{The corresponding t-SNE projections and embedding-space analysis are provided in the supplementary material.}

Together, these observations provide a mechanistic basis for the reduced interference measured under narrow-to-moderate shifts in \cref{sec:results_stability}, and equally for its reversal under the extreme shift of \cref{sec:results_eyepacs}: the same locality that isolates a small update leaves the source unprotected once adaptation forces the active-support union $\Omega_{\mathcal{U}}$ to expand across much of the input domain, as it must when fitting a modality as distant as OCT. The mechanism that grants stability under small shifts is therefore also the one that predicts its limits.

\subsection{Ablation: Isolating Locality}
\label{sec:ablation_locality}
The retention benefit could stem from confounds
other than locality—capacity, parameterization, optimization, or the base path.
To isolate locality, we compare two metric-learner variants \emph{identical
except in basis support}: the compact-support B-spline (local) and a Legendre
basis (global). Both share the same connectivity, per-edge coefficient count
$\left(\texttt{grid\_size}+\texttt{spline\_order}\right)$, dense base path, and optimizer, so
the arms are strictly parameter-matched; only the \emph{locality of functional
influence} differs.

\textbf{Setup.} We run the full pipeline (Conv4, $84$px) under each variant on
two narrow-gap transfers, reporting source-retention $\Delta$ at
$k\in\{1,5,10\}$. To confirm the arms differ in locality, we report
\emph{grad-sp}: the per-input fraction of metric coefficients receiving
non-negligible adaptation gradient, an empirical measure of
Proposition~\ref{prop:locality}'s $\partial y/\partial c$ support (low $=$
local). Adaptation is gradient-clipped for stability; remaining
hyperparameters follow Sec.~\ref{sec:setup}. Both arms reach comparable
post-Stage~1 source accuracy, ruling out underfitting. The resulting locality
and source-retention measurements are reported in
Table~\ref{tab:ablation_locality}.

\begin{table}[t]
\centering
\caption{Locality ablation. Local (B-spline) vs.\ global (Legendre) metric at
matched parameters. $\Delta_k = \mathrm{Acc}_{post} - \mathrm{Acc}_{pre}$ is
the change in source accuracy after $k$-shot target adaptation ($\Delta\!\geq\!0$
means source knowledge is retained). \emph{grad-sp} confirms the arms differ
in gradient locality; the local arm retains source accuracy where the global arm
forgets.}
\label{tab:ablation_locality}
\resizebox{\linewidth}{!}{%
\begin{tabular}{llcccc}
\toprule
Transfer & Basis & grad-sp & $\Delta_1$ & $\Delta_5$ & $\Delta_{10}$ \\
\midrule
\multirow{2}{*}{Path$\to$Blood}
& B-spline (local)   & 0.459 & $-0.013$ & $\mathbf{+0.007}$ & $\mathbf{+0.002}$ \\
& Legendre (global)  & 0.727 & $-0.009$ & $-0.012$ & $-0.013$ \\
\midrule
\multirow{2}{*}{HAM$\to$BCN}
& B-spline (local)   & 0.482 & $\mathbf{+0.009}$ & $-0.004$ & $\mathbf{+0.004}$ \\
& Legendre (global)  & 0.593 & $-0.015$ & $+0.004$ & $-0.010$ \\
\bottomrule
\end{tabular}}
\end{table}

\textbf{Findings.} As shown in Table~\ref{tab:ablation_locality}, the local
basis retains source accuracy where the global basis forgets: on
Path$\to$Blood the B-spline arm is non-negative at $5$/$10$-shot while
Legendre is uniformly negative; on HAM$\to$BCN it is positive at $1$/$10$-shot
against a mostly-forgetting global arm. The \emph{grad-sp} gap
($0.46$--$0.48$ vs.\ $0.59$--$0.73$) confirms the arms genuinely differ in
locality. As the arms are parameter-matched and differ only in basis support,
the retention gap is attributable to locality, not capacity or parameterization.

\section{Conclusion}
\label{sec:conclusion}

This paper studied catastrophic forgetting in sequential few-shot adaptation for medical image classification and introduced KAML, which addresses the problem structurally: replacing globally coupled linear transformations in the metric learner and task-specific classifier with KAN layers yields coefficient updates whose functional influence is provably confined to compact B-spline supports (\cref{prop:locality}). Empirically, KAML improves few-shot classification performance under identical Conv4 and ResNet-25 backbones at a modest computational overhead, and exhibits reduced---often reversed---adaptation-induced source-task degradation across a spectrum of narrow-to-moderate sequential shifts (MedMNIST in both directions, and the larger CRCH and BCN20000 benchmarks), remaining competitive with an EWC-regularized MLP without its Fisher-matrix estimation or penalty-strength search. The same locality analysis also predicts where the approach fails: under an extreme fundus$\rightarrow$OCT modality shift, fitting the target demands wide-support coefficient movement, the active-support union expands over source-relevant regions, and KAML forgets more than the baselines. Localized plasticity is therefore best understood as an inductive bias that mitigates forgetting while the required adaptation stays spatially local. Parameter heatmaps and functional visualizations show that the realized updates are sparse and localized in exactly that regime. Future work will explore combining localized parameterization with explicit anchoring (e.g., EWC) for abrupt modality shifts, scaling to higher-resolution datasets, reducing the cost of spline evaluation, deriving quantitative interference bounds from the locality property, and extension to continual and cross-modal medical learning scenarios.



{\small
\begin{thebibliography}{99}

\bibitem{bertinetto2018r2d2}
L.~Bertinetto, J.~F. Henriques, P.~H. Torr, and A.~Vedaldi.
\newblock Meta-learning with differentiable closed-form solvers.
\newblock {\em arXiv preprint arXiv:1805.08136}, 2018.

\bibitem{bcn20000}
M.~Combalia, N.~C.~F. Codella, V.~Rotemberg, B.~Helba, V.~Vilaplana, O.~Reiter, C.~Carrera, A.~Barreiro, A.~C. Halpern, S.~Puig, and J.~Malvehy.
\newblock {BCN20000}: Dermoscopic lesions in the wild.
\newblock {\em arXiv preprint arXiv:1908.02288}, 2019.

\bibitem{messidor2014}
E.~Decenci{\`e}re, X.~Zhang, G.~Cazuguel, B.~La{\"y}, B.~Cochener, C.~Trone, P.~Gain, R.~Ordonez, P.~Massin, A.~Erginay, et~al.
\newblock Feedback on a publicly distributed image database: the {Messidor} database.
\newblock {\em Image Analysis \& Stereology}, 33(3):231--234, 2014.

\bibitem{eyepacs2015}
E.~Dugas, Jorge, and W.~Cukierski.
\newblock Diabetic retinopathy detection.
\newblock Kaggle, 2015.
\newblock \url{https://kaggle.com/competitions/diabetic-retinopathy-detection}.

\bibitem{finn2017maml}
C.~Finn, P.~Abbeel, and S.~Levine.
\newblock Model-agnostic meta-learning for fast adaptation of deep networks.
\newblock In {\em International Conference on Machine Learning}, pages 1126--1135. PMLR, 2017.

\bibitem{gordon2018versa}
J.~Gordon, J.~Bronskill, M.~Bauer, S.~Nowozin, and R.~E. Turner.
\newblock Versa: Versatile and efficient few-shot learning.
\newblock In {\em Third Workshop on Bayesian Deep Learning}, 2018.

\bibitem{jiang2022mlml}
H.~Jiang, M.~Gao, H.~Li, R.~Jin, H.~Miao, and J.~Liu.
\newblock Multi-learner based deep meta-learning for few-shot medical image classification.
\newblock {\em IEEE Journal of Biomedical and Health Informatics}, 27(1):17--28, 2022.

\bibitem{kather2019}
J.~N. Kather, J.~Krisam, P.~Charoentong, T.~Luedde, E.~Herpel, C.-A. Weis, T.~Gaiser, A.~Marx, N.~A. Valous, D.~Ferber, et~al.
\newblock Predicting survival from colorectal cancer histology slides using deep learning: A retrospective multicenter study.
\newblock {\em PLoS Medicine}, 16(1):e1002730, 2019.

\bibitem{kather2016multi}
J.~N. Kather, C.-A. Weis, F.~Bianconi, S.~M. Melchers, L.~R. Schad, T.~Gaiser, A.~Marx, and F.~G. Z\"{o}llner.
\newblock Multi-class texture analysis in colorectal cancer histology.
\newblock {\em Scientific Reports}, 6(1):27988, 2016..


\bibitem{kirkpatrick2017ewc}
J.~Kirkpatrick, R.~Pascanu, N.~Rabinowitz, J.~Veness, G.~Desjardins, A.~A. Rusu, K.~Milan, J.~Quan, T.~Ramalho, A.~Grabska-Barwinska, et~al.
\newblock Overcoming catastrophic forgetting in neural networks.
\newblock {\em Proceedings of the National Academy of Sciences}, 114(13):3521--3526, 2017.

\bibitem{lee2025kanforget}
A.~Lee, H.~M. Gomes, Y.~Zhang, and W.~B. Kleijn.
\newblock Kolmogorov-arnold networks still catastrophically forget but differently from mlp.
\newblock In {\em Proceedings of the AAAI Conference on Artificial Intelligence}, volume~39, pages 18053--18061, 2025.

\bibitem{liu2024kan}
Z.~Liu, Y.~Wang, S.~Vaidya, F.~Ruehle, J.~Halverson, M.~Solja{\v{c}}i{\'c}, T.~Y. Hou, and M.~Tegmark.
\newblock Kan: Kolmogorov-arnold networks.
\newblock {\em arXiv preprint arXiv:2404.19756}, 2024.

\bibitem{oct2021}
O.~S. Naren.
\newblock Retinal {OCT} image classification -- {C8}.
\newblock Kaggle, 2021.
\newblock \url{https://doi.org/10.34740/KAGGLE/DSV/2736749}.

\bibitem{raghu2019anil}
A.~Raghu, M.~Raghu, S.~Bengio, and O.~Vinyals.
\newblock Rapid learning or feature reuse? towards understanding the effectiveness of maml.
\newblock {\em arXiv preprint arXiv:1909.09157}, 2019.

\bibitem{serra2018hat}
J.~Serra, D.~Suris, M.~Miron, and A.~Karatzoglou.
\newblock Overcoming catastrophic forgetting with hard attention to the task.
\newblock In {\em International Conference on Machine Learning}, pages 4548--4557. PMLR, 2018.

\bibitem{snell2017protonet}
J.~Snell, K.~Swersky, and R.~Zemel.
\newblock Prototypical networks for few-shot learning.
\newblock In {\em Advances in Neural Information Processing Systems}, volume~30, 2017.

\bibitem{sung2018relation}
F.~Sung, Y.~Yang, L.~Zhang, T.~Xiang, P.~H. Torr, and T.~M. Hospedales.
\newblock Learning to compare: Relation network for few-shot learning.
\newblock In {\em Proceedings of the IEEE Conference on Computer Vision and Pattern Recognition}, pages 1199--1208, 2018.

\bibitem{ham10000}
P.~Tschandl, C.~Rosendahl, and H.~Kittler.
\newblock The {HAM10000} dataset, a large collection of multi-source dermatoscopic images of common pigmented skin lesions.
\newblock {\em Scientific Data}, 5:180161, 2018.

\bibitem{yang2021medmnist}
J.~Yang, R.~Shi, and B.~Ni.
\newblock Medmnist classification decathlon: A lightweight automl benchmark for medical image analysis.
\newblock In {\em IEEE 18th International Symposium on Biomedical Imaging (ISBI)}, pages 191--195, 2021.

\bibitem{yang2023medmnistv2}
J.~Yang, R.~Shi, D.~Wei, Z.~Liu, L.~Zhao, B.~Ke, H.~Pfister, and B.~Ni.
\newblock Medmnist v2 - a large-scale lightweight benchmark for 2d and 3d biomedical image classification.
\newblock {\em Scientific Data}, 10(1):41, 2023.

\end{thebibliography}
}
\end{document}